%% file: main.tex
\pdfoutput=1
\documentclass[11pt,a4paper]{article}

\usepackage[a4paper,margin=2.25cm,top=2.2cm,bottom=2.3cm]{geometry}
\usepackage[T1]{fontenc}
\usepackage{lmodern}
\usepackage{amsmath,amssymb,amsthm}
\usepackage{graphicx}
\usepackage{booktabs}
\usepackage{tabularx}
\usepackage{array}
\usepackage{caption}
\usepackage{enumitem}
\usepackage{microtype}
\usepackage{xcolor}
\usepackage{float}
\usepackage[colorlinks=true,linkcolor=accent,citecolor=accent,urlcolor=accent]{hyperref}

\setlist{nosep,leftmargin=*}
\definecolor{accent}{HTML}{162F42}
\definecolor{muted}{HTML}{465D70}
\definecolor{softbg}{HTML}{F4F6F9}
\definecolor{rulecol}{HTML}{CBD5E1}

\makeatletter
\renewcommand\section{\@startsection{section}{1}{\z@}%
  {-2.4ex \@plus -0.5ex \@minus -0.2ex}%
  {0.9ex \@plus 0.2ex}%
  {\normalfont\large\sffamily\bfseries\color{accent}}}
\renewcommand\subsection{\@startsection{subsection}{2}{\z@}%
  {-1.8ex \@plus -0.4ex \@minus -0.2ex}%
  {0.55ex \@plus 0.2ex}%
  {\normalfont\normalsize\sffamily\bfseries\color{accent}}}
\renewcommand\paragraph{\@startsection{paragraph}{4}{\z@}%
  {1.0ex \@plus 0.3ex \@minus -0.2ex}%
  {-0.8em}%
  {\normalfont\normalsize\sffamily\bfseries\color{black}}}
\makeatother

\newtheoremstyle{editorial}%
  {7pt}{7pt}{\normalfont}{}{\sffamily\bfseries\color{accent}}{.}{0.5em}{}
\theoremstyle{editorial}
\newtheorem{proposition}{Proposition}

\newsavebox{\absbox}
\newenvironment{abstractbox}{%
  \par\vspace{0.5em}%
  \begin{lrbox}{\absbox}%
    \begin{minipage}{\dimexpr\linewidth-22.4pt\relax}%
      {\sffamily\bfseries\small\color{accent} ABSTRACT}\\[4pt]%
      \small\noindent\ignorespaces%
}{%
    \end{minipage}%
  \end{lrbox}%
  \noindent\begingroup\setlength{\fboxsep}{10pt}%
  {\color{accent}\vrule width 2.4pt}%
  \colorbox{softbg}{\usebox{\absbox}}%
  \endgroup\par\vspace{0.9em}%
}

\makeatletter
\def\ps@editorial{%
  \def\@oddhead{\footnotesize\sffamily\color{muted}Checking Clinical Risk Models for Directional Reversals and Incompatible Outcomes\hfill\thepage}%
  \def\@oddfoot{}%
  \let\@evenhead\@oddhead%
  \let\@evenfoot\@oddfoot%
}
\makeatother
\input{numbers}

\hypersetup{
  pdftitle={Checking Clinical Risk Models for Directional Reversals and Incompatible Nested Outcomes},
  pdfauthor={Zhiyu Liu, Xinyu Yang}
}

\begin{document}
\thispagestyle{plain}

\noindent{\color{accent}\rule{\linewidth}{1.6pt}}\par\vspace{8pt}
{\LARGE\sffamily\bfseries\color{accent}\raggedright
Checking Clinical Risk Models for Directional Reversals and Incompatible Nested Outcomes\par}
\vspace{8pt}
\noindent{\normalsize\sffamily\bfseries Zhiyu Liu\textsuperscript{1} \qquad Xinyu Yang\textsuperscript{2,*}}\par\vspace{4pt}
\noindent{\small\sffamily\color{muted}
\textsuperscript{1}\,Tianjin Medical University, Tianjin, China; \href{mailto:07eb1f@gmail.com}{07eb1f@gmail.com}\\
\textsuperscript{2}\,Tianjin Medical University General Hospital, Tianjin, China; \href{mailto:yangxinyu@tmu.edu.cn}{yangxinyu@tmu.edu.cn}\\
\textsuperscript{*}\,Corresponding author \quad $\cdot$ \quad December 2026\par}
\vspace{4pt}
\noindent{\color{rulecol}\rule{\linewidth}{0.7pt}}\par

\begin{abstractbox}
A clinical prediction system can assign higher 14-day than 6-month mortality to the same patient even when predicted risks never fall as severity worsens. We evaluated two within-patient checks---directional reversals and incompatible nested-outcome probabilities---across seven model families: linear, sign-constrained and spline logistic regression, unconstrained and monotone gradient-boosted trees, and two tabular foundation models (TabPFN-3.5 and TabICL-v2).

In the International Stroke Trial (\istTrain{} training patients, 1991--1993; \istEval{} evaluation patients across \istHospEval{} hospitals, 1994--1995-03), separate models were fitted for 14-day death, 6-month death, and 6-month death or dependency. A narrower outcome exceeded a broader one by $>1$ percentage point (pp) in \istHgbGtOneN{} patients (\istHgbGtOne{}) for unconstrained trees, \istMonoHgbGtOneN{} (\istMonoHgbGtOne{}) for monotone trees, \istPfnGtOneN{} (\istPfnGtOne{}) for TabPFN-3.5, \istIclGtOneN{} (\istIclGtOne{}) for TabICL-v2, and \istLrGtOneMasked{} for regression. Monotone trees passed all 12 directional checks yet still produced \istMonoHgbGtOneN{} incompatible cases (max \istMonoHgbMaxD{}\,pp). Equal-weight isotonic projection restored order for every model: across 21 model--outcome pairs, cohort AUROC changed by \istPavDaurocMin{} to \istPavDaurocMax{} (largest absolute change \istPavDaurocAbsMax{}), yet in the most discrepant tree case both mortality estimates shifted by \istHgbMaxShift{}\,pp each.

Across \simOneDraws{} simulated cohorts ($N=500$) with strictly monotonic risk, unconstrained models spanned mean AUROC \simOneHgbAuc{}--\simOneLrAuc{} yet dropped risk $>1$\,pp in $>5\%$ of patients on creatinine $+1$\,mg/dL in \simOneHgbCreGtFive{}/100 tree fits (\simOneTopHgbCre{}/50 top-AUROC fits), \simOnePfnCreGtFive{}/100 TabPFN-3.5 (\simOneTopPfnCre{}/50) and \simOneIclCreGtFive{}/100 TabICL-v2 (\simOneTopIclCre{}/50). Under multi-organ interactions, additive MonotoneTabPFN-3.5 preserved accuracy at one biomarker but degraded oracle log-loss at four (\sTwoMkFourOllDiffFive{}, \sTwoMkFourOllDiffOneK{}). Clinical risk systems reporting nested outcomes require direct probability-ordering audits alongside directional constraints.
\end{abstractbox}

\section{Introduction}

A clinician who receives multiple risk estimates for the same patient should be able to read them together. Anyone who dies within 14 days after acute stroke has also died by 6 months, and anyone who dies by 6 months has also experienced 6-month death or dependency. When these endpoints come from separately fitted binary models, the shorter-term or narrower estimate can exceed the broader one. Routine clinical validation focuses on cohort discrimination---typically the area under the receiver operating characteristic curve (AUROC)---alongside calibration and clinical net benefit \cite{vancalster2019,austin2019,vickers2006,collins2024}, leaving such within-patient contradictions untested.

A second check arises when a single clinical predictor worsens while all other inputs stay fixed: if age increases or consciousness deteriorates from alert to drowsy, does predicted mortality fall? These two checks differ sharply in epistemic standing. Probability nesting across subset events follows strictly from event definitions, whereas directional monotonicity relies on clinical judgement about a specific predictor and setting. Previous work has shown that models with similar cohort AUROC can diverge sharply on individual risk estimates across algorithms \cite{li2020}, tuning losses \cite{vereijken2026}, or bootstrap resamples \cite{riley2020,riley2023}, and post-hoc feature attributions cannot substitute for structural checks \cite{rudin2019,ghassemi2021}. Separately, counterfactual testing with monotonic constraints has been used to catch treatment-paradox risk reversals in cancer recurrence that evaded AUROC and SHAP \cite{abbas2026}, while isotonic regression has reconciled multi-horizon survival curves after heart transplantation \cite{ahadydolatsara2020,barlow1972,jordan2022}. Yet these two lines of work have never been tested together: it remains unknown whether models that pass feature-level directional checks still violate nested-outcome probability ordering for the same patient, or how tiny cohort-level changes after projection compare with the size of individual risk revisions.

A parallel gap concerns how modern flexible learners fail directional checks and what accuracy is lost when monotonicity is enforced. Clinical modelling increasingly pairs classical regression and gradient-boosted trees with tabular foundation models (TFMs) such as TabPFN \cite{hollmann2025,jager2026} and TabICL / TabICLv2 \cite{qu2025,qu2026}. Unlike linear regression, non-linear models can reverse direction locally inside specific covariate regions without announcing the failure in a coefficient table. Moreover, enforcing monotonicity differs structurally across learners: direct sign or tree constraints \cite{gupta2016} contrast with additive post-hoc monotone wrappers for in-context TFMs or teacher--student distillation \cite{hinton2015} where licences permit, leaving open whether high-AUROC fits remain vulnerable and how multi-feature constraints behave under organ-failure interactions.

These two gaps converge on a single question: do clinical risk models that satisfy cohort discrimination and directional monotonicity still contradict themselves on individual patients, and what are the real costs of repairing both failures? We address this question first in a retrospective temporal split of the International Stroke Trial (IST-1) \cite{ist1997,sandercock2011} and then across two known-truth simulation studies designed to isolate directional reversal mechanisms and monotonic repair trade-offs.

\section{Methods}

\subsection{Problem formulation and exact properties of isotonic projection}

Let $x \in \mathbb{R}^p$ denote a patient's baseline predictors at time $t_0$. For a binary outcome $Y \in \{0,1\}$ and predictor $\hat{p}(x) \in (0,1)$, a single-feature worsening perturbation replaces coordinate $k$ with $x'_k = x_k + \delta_k$ ($\delta_k > 0$ for risk-increasing predictors) strictly among eligible patients whose perturbed value stays within the physiological domain without boundary clipping. We summarise directional reversals by the proportion of eligible patients whose predicted risk drops strictly ($\Delta\hat{p} = \hat{p}(x') - \hat{p}(x) < -10^{-9}$) or by more than 1 percentage point ($\Delta\hat{p} < -0.01$).

For three nested binary events $E_1 \subseteq E_2 \subseteq E_3$ predicted at $t_0$ with observed labels $Y_1 \le Y_2 \le Y_3$ and finite predictions $(\hat{p}_1, \hat{p}_2, \hat{p}_3) \in [0,1]^3$, each patient's maximum nested ordering excess is
\begin{equation}
  D(x) = \max\bigl(0,\; \hat{p}_1(x) - \hat{p}_2(x),\; \hat{p}_1(x) - \hat{p}_3(x),\; \hat{p}_2(x) - \hat{p}_3(x)\bigr).
\end{equation}
Equal-weight probability-scale pool-adjacent-violators (PAV) projection \cite{barlow1972} restores order row-wise without retraining via $(\tilde{p}_1, \tilde{p}_2, \tilde{p}_3) = \arg\min_{q_1 \le q_2 \le q_3} \sum_{k=1}^3 (q_k - \hat{p}_k)^2$. We include logit-scale PAV ($\operatorname{logit}\hat{p}_k$) as a sensitivity analysis. Two exact properties govern how PAV interacts with accuracy and feature monotonicity (proofs and counterexample in Appendix~\ref{app:proofs}):

\begin{proposition}[Summed proper-loss non-increase vs.\ individual-outcome trade-off \cite{jordan2022}]
\label{prop:loss}
If observed binary labels satisfy $Y_1 \le Y_2 \le Y_3$ and $(\hat{p}_1, \hat{p}_2, \hat{p}_3) \in [\epsilon, 1-\epsilon]^3$ is projected to $(\tilde{p}_1, \tilde{p}_2, \tilde{p}_3)$ by equal-weight probability-scale PAV with identical clipping bounds, then $\sum_{k=1}^3 \ell(\tilde{p}_k, Y_k) \le \sum_{k=1}^3 \ell(\hat{p}_k, Y_k)$ for both log-loss and Brier score. However, an individual outcome's loss $\ell(\tilde{p}_k, Y_k)$ can strictly increase.
\end{proposition}

\begin{proposition}[Coordinate-wise monotonicity preservation under equal-weight PAV \cite{nemeth2016}]
\label{prop:iso}
If a predictor perturbation leaves all three raw probabilities non-decreasing ($\hat{p}_k(x') \ge \hat{p}_k(x)$ for $k=1,2,3$), then equal-weight PAV preserves that direction for every outcome ($\tilde{p}_k(x') \ge \tilde{p}_k(x)$ for $k=1,2,3$). However, projection need not remove---and can alter---pre-existing directional reversals.
\end{proposition}

Proposition~\ref{prop:loss} establishes that summed proper-loss non-increase is a mathematical consequence of nested labels rather than an empirical finding; the empirical questions are contradiction prevalence, individual shift magnitude, and per-outcome cost. Proposition~\ref{prop:iso} explains mathematically why structural monotonicity during training composes cleanly with row-wise PAV at deployment.

\subsection{Clinical evaluation in the International Stroke Trial (IST-1)}

The International Stroke Trial randomised \istTotal{} patients with suspected acute ischaemic stroke across 36 countries and 467 hospitals \cite{ist1997,sandercock2011}. Version 2 of the public dataset is available from University of Edinburgh DataShare (doi:10.7488/ds/104) under the Open Data Commons Attribution License. We restricted this study to patients randomised between January 1991 and March 1995 (\istWindow{} records) so that post-March 1995 records used as an independent hold-out in separate studies did not enter model fitting or evaluation. A standalone line-by-line filter extracted the 1991-01 to 1995-03 window, and the analysis script verified date bounds, unique patient identifiers, binary outcome domains, and strict observed label nesting $Y_{14\text{d}} \le Y_{6\text{m}} \le Y_{\text{DD6m}}$ (zero conflicts) before fitting.

Excluding \istIncomp{} records with incomplete outcomes yielded \istComplete{} patients, partitioned retrospectively by randomisation month into \istTrain{} training patients (1991-01 to 1993-12) and \istEval{} evaluation patients across \istHospEval{} hospitals (1994-01 to 1995-03). Because 6-month endpoints require 6 months of follow-up, this split is a retrospective temporal evaluation rather than prospective deployment on 1 January 1994. We entered 25 randomisation variables into every model. These comprised age, ordinal consciousness (alert, drowsy, unconscious, plus an unknown indicator), sex, eight neurological deficits and unassessable deficit count, and stroke syndrome indicators (lacunar reference). We also included atrial fibrillation, systolic blood pressure (unconstrained given its U-shaped prognostic association in IST-1 \cite{leonardibee2002}), symptoms on waking, pre-randomisation CT and visible infarct, hours from onset (unconstrained), and prior aspirin or heparin. We excluded treatment allocation and post-randomisation variables.

We fitted seven model families separately to 14-day death, 6-month death, and 6-month death or dependency:
\begin{itemize}
\item \textbf{Regression:} \texttt{Unconstrained-LR} used L2-penalised L-BFGS-B logistic regression with in-fold median imputation, missingness indicators and standardisation across 5-fold stratified CV on log-loss. \texttt{Sign-LR} added non-negative bounds on age, consciousness, the eight deficits and atrial fibrillation, while \texttt{Spline-LR} used fold-wise full-pipeline \texttt{GridSearchCV} with 4-knot cubic B-splines and shuffled stratified 5-fold CV.
\item \textbf{Gradient-boosted trees:} early-stopped \texttt{HistGBDT} and domain-constrained \texttt{Mono-HistGBDT}.
\item \textbf{Tabular foundation models:} \texttt{TabPFN-3.5} (chunked in-context inference, telemetry disabled) and \texttt{TabICL-v2} (local BSD-3 checkpoint, 8 estimators).
\end{itemize}
Paired constrained and unconstrained models shared identical training seeds (\texttt{Sign-LR} with \texttt{Unconstrained-LR}; \texttt{Mono-HistGBDT} with \texttt{HistGBDT}; secondary \texttt{MonotoneTabPFN-3.5} [$K=1$, age] on 6-month death with \texttt{TabPFN-3.5}). We excluded synthetic-table distillation from IST-1 primary analyses, and evaluated the trial's supplied prognostic formula (\texttt{expd14}, \texttt{expd6}, \texttt{expdd}) strictly as a descriptive historical reference without altering any other model's denominator.

Our pre-specified primary clinical measure was the proportion of evaluation patients with $D(x) > 0.01$ ($>1$\,pp across any of the three nested pairs). We co-reported strict contradictions ($D > 10^{-9}$), mean and maximum $D$, and same-threshold discordance ($\hat{p}_a \ge \tau > \hat{p}_b$ for $a < b$ at $\tau = 10\%$ and $20\%$). We assessed per-outcome performance via AUROC (higher is better), log-loss and Brier score (lower is better), calibration slope, calibration-in-the-large (CITL), and canonical LOWESS integrated calibration index (ICI, $\text{frac}=2/3$, lower is better, with $0.30$ and $0.75$ sensitivities \cite{austin2019}). We quantified evaluation uncertainty for fixed fitted models with 500 paired patient-level and 500 hospital-cluster bootstrap resamples across all \istHospEval{} hospitals, using exact two-sided 95\% Clopper--Pearson binomial intervals \cite{clopper1934} as i.i.d.\ references at zero-event boundaries. Secondary directional checks tested four perturbations: age $+10$ years ($\text{age}\le 89$, $n=\istAgeN{}$), alert $\to$ drowsy ($n=\istAlertN{}$), drowsy $\to$ unconscious ($n=\istDrowsyN{}$), and adding arm/hand deficit strictly where \texttt{arm\_hand\_deficit} $=0$ and \texttt{n\_unassessable} $=0$ ($n=\istArmN{}$). Per small-cell disclosure standards (\texttt{MIN\_CELL} $=5$), we masked counts between 1 and 4 as $<5$ without plotting raw bar lengths, intervals, or heatmap shading.

\subsection{Known-truth simulations (Sim-1 and Sim-2)}

Because observational data cannot prove ground-truth directional monotonicity, we constructed two correlated 12-feature acute-care data-generating processes (DGPs) in which true log-odds are strictly non-decreasing everywhere across nine risk predictors---age, systolic blood pressure drop, creatinine, lactate, a standardised biomarker, shock, coma, and two binary comorbidities---and identically zero across three correlated noise variables.

\begin{itemize}
\item \textbf{Sim-1 (100 independent cohorts, \texttt{DGP-A-Smooth}):} Smooth main effects combined with interactions between age and shock and between lactate and coma. Across \simOneDraws{} independent development cohorts ($N=500$; mean observed event rate 28.7\%), each model was evaluated on the same independent cohort ($N_{\text{eval}}=2{,}000$; observed event rate 29.2\%) under four headroom-exact perturbations: lactate $+2$\,mmol/L, creatinine $+1$\,mg/dL, age $+10$ years ($\text{age}\le 85$), and onset coma ($0 \to 1$). In an exploratory within-model analysis, we split each learner's 100 fits into its top-50 and bottom-50 fits by test AUROC and counted fits in which $>5\%$ of eligible patients dropped $>1$\,pp.
\item \textbf{Inference-jitter negative control (\texttt{DGP-B-Complex}, $N=3{,}000$, $B=8$):} To rule out stochastic inference or row-order noise as the source of TFM directional reversals, we decomposed pairwise decision-flip rates at $\tau=0.20$ across six regimes: identical fitted object (\texttt{fixed\_repeat}), row permutation, seed change, joint permutation and seed change, 3{,}000-row subsamples from a 10{,}000-patient pool, and independent 3{,}000-patient cohorts.
\item \textbf{Sim-2 (Monotonic repair trade-offs, \texttt{DGP-B-Complex}):} We combined threshold effects with four supermodular interactions---cardiovascular $\times$ metabolic, renal $\times$ metabolic, coma $\times$ cardiovascular, and age $\ge 70$ $\times$ both comorbidities---across 8 paired cohorts at $N=500$ and $N=1{,}000$. We evaluated both observed-label log-loss and oracle log-loss against true probabilities $p^*(x)$. We compared unconstrained baselines against direct constraints (\texttt{Sign-LR}, \texttt{Mono-HistGBDT}) and official Apache-2.0 \texttt{MonotoneTabPFNClassifier} wrapping \texttt{TabPFN-3.5} at $K=1$ (lactate) and $K=4$ (age, systolic BP drop, creatinine, lactate; $n_{\text{grid}}=16$, constructing up to $1+16K$ input rows per patient). We also distilled BSD-3 \texttt{TabICL-v2} into unconstrained (\texttt{Distilled-Free}) and monotone (\texttt{Distilled-Mono}) tree students on identical synthetic rank-Gaussian copula queries ($8{,}000$ unlabeled rows preserving binary marginals), with training-set intercept recalibration and a \texttt{NoRecal} ablation. We excluded \texttt{TabPFN-3.5} distillation to comply with its licence terms (\S2(d)).
\end{itemize}

\subsection{Pre-specification and analysis timing}

The eligible IST-1 time window, retrospective temporal split, primary clinical measure ($D>0.01$), model set, and non-inferiority tolerances ($\Delta\text{AUROC} \ge -0.005$, $\Delta\text{Log-Loss} \le +0.003$) were specified before running the clinical analysis for this study. Two informative summaries were added after initial inspection and are labelled explicitly: the within-model top-50 AUROC split in Sim-1 (exploratory), and the algebraic calculation of individual mortality probability shifts at the largest observed IST-1 ordering discrepancy (post-hoc descriptive).

\section{Results}

\subsection{IST-1: Models passing directional checks still give incompatible nested probabilities}

In the evaluation cohort of \istEval{} patients across \istHospEval{} hospitals (\istEvFourteen{} 14-day deaths, \istEvSix{} 6-month deaths, and \istEvDD{} 6-month deaths or dependency), all seven model families achieved 100.0\% finite prediction coverage with zero LOWESS calibration fallbacks. Raw discrimination was highest for \texttt{TabPFN-3.5} on 14-day death (AUROC \istPfnAucFourteen{}) and 6-month death (\istPfnAucSix{}), and marginally highest for \texttt{TabICL-v2} on 6-month death or dependency (\istIclAucDD{} vs.\ \istPfnAucDD{} for \texttt{TabPFN-3.5}; Table~\ref{tab:ist1}).

\begin{figure}[t]
\centering
\includegraphics[width=\linewidth]{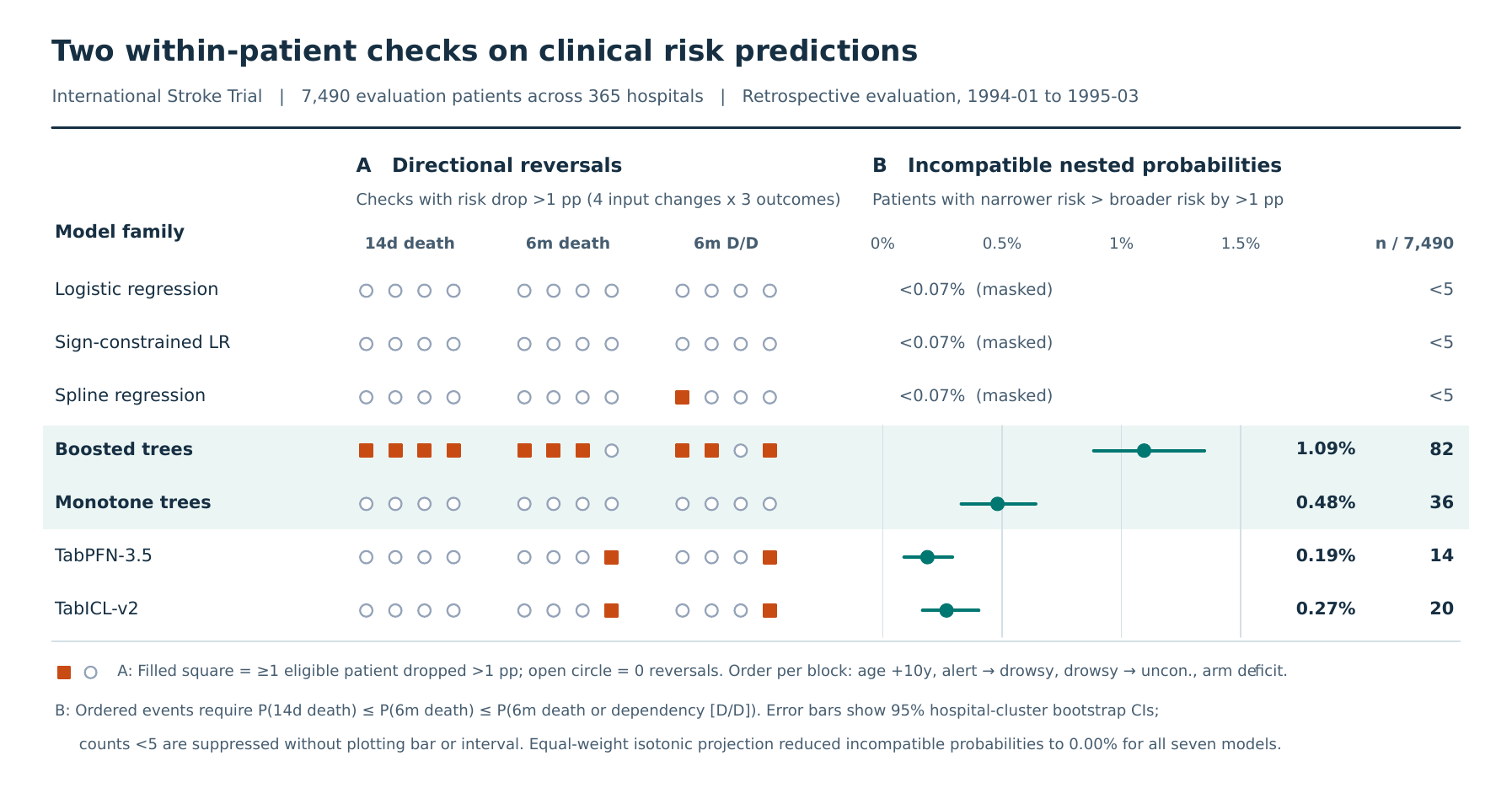}
\caption{Directional reversals and incompatible nested-outcome probabilities across seven model families in the International Stroke Trial (\istEval{} patients, \istHospEval{} hospitals). \textbf{A}, Each symbol represents one predictor change on one outcome; filled squares denote $\ge 1$ eligible patient whose predicted risk fell by $>1$\,pp. \textbf{B}, Proportion of patients for whom any narrower outcome exceeded a broader outcome by $>1$\,pp, with 95\% hospital-cluster bootstrap CIs. Monotone trees passed all 12 directional checks yet produced \istMonoHgbGtOneN{} incompatible cases.}
\label{fig:hero}
\end{figure}

Figure~\ref{fig:hero} presents the central clinical contrast. Across the 12 directional checks (4 predictor changes $\times$ 3 outcomes), unconstrained \texttt{HistGBDT} showed $>1$\,pp risk drops in 10 of 12 checks (full matrix in Table~\ref{tab:ist1dir}, Appendix~\ref{app:tables}). Adding 10 years of age lowered predicted 14-day mortality by $>1$\,pp in \istHgbAgeFourteen{} of eligible patients (maximum drop \istHgbAgeFourteenMin{}\,pp), and adding an arm deficit lowered 6-month death or dependency in \istHgbArmDD{}. Paired-seed \texttt{Mono-HistGBDT} reduced all 12 directional checks to exact 0.00\%. It also improved AUROC, log-loss, Brier score and ICI over \texttt{HistGBDT} on every outcome (e.g.\ 14-day death AUROC \istHgbAucFourteen{} $\to$ \istMonoHgbAucFourteen{}, log-loss \istHgbLlFourteen{} $\to$ \istMonoHgbLlFourteen{}).

Yet passing all 12 directional checks did not prevent nested-outcome probability contradictions (Figure~\ref{fig:hero}B, Table~\ref{tab:ist1}). Every model family produced patients for whom a narrower outcome exceeded a broader outcome by $>1$\,pp. Rates were \istLrGtOneMasked{} across the three regression models (strict $D>0$ in 7 to 42 patients), \istRefGtOne{} (\istRefGtOneN{}, max \istRefMaxD{}\,pp) for the trial's formula, \istPfnGtOne{} (\istPfnGtOneN{}, hospital 95\% CI \istPfnGtOneCi{}, max \istPfnMaxD{}\,pp) for \texttt{TabPFN-3.5}, and \istIclGtOne{} (\istIclGtOneN{}, \istIclGtOneCi{}, max \istIclMaxD{}\,pp) for \texttt{TabICL-v2}. Boosted trees showed the highest burden: \istMonoHgbGtOne{} (\istMonoHgbGtOneN{}, \istMonoHgbGtOneCi{}, max \istMonoHgbMaxD{}\,pp) for \texttt{Mono-HistGBDT} and \istHgbGtOne{} (\istHgbGtOneN{}, \istHgbGtOneCi{}, max \istHgbMaxD{}\,pp) for unconstrained \texttt{HistGBDT}. Each row counts independently across the cohort. On secondary directional checks, \texttt{Unconstrained-LR} and \texttt{Sign-LR} recorded 0.00\% reversals at $N_{\text{train}}=\istTrain{}$. \texttt{TabPFN-3.5} and \texttt{TabICL-v2} showed 0.00\% reversals on age and consciousness transitions, but retained localised drops on \texttt{add\_arm\_deficit} (\istPfnArmSix{} for \texttt{TabPFN-3.5} on 6-month death; \istIclArmDD{} for \texttt{TabICL-v2} on 6-month death or dependency; Figure~\ref{fig:ist1pav}B). Paired \texttt{MonotoneTabPFN-3.5} ($K=1$, age) maintained 0.00\% age reversals on 6-month death at AUROC \istMtPfnAucSix{} (vs.\ \istPfnAucSix{} raw).

\begin{table}[t]
\centering
\caption{Primary clinical evaluation in IST-1 (\istTrain{} training patients 1991--1993; \istEval{} evaluation patients across \istHospEval{} hospitals 1994--1995-03). All models achieved 100\% finite coverage and exact 0.00\% strict ordering errors after probability-scale and logit-scale PAV. Counts 1--4 and their exact percentages, intervals, and extrema are masked (\texttt{MIN\_CELL} $=5$). \textsuperscript{a}Post-hoc descriptive shift ($D/2$) applied by equal-weight PAV to each mortality probability in the patient with maximum discrepancy (exact because $\max(\hat{p}_1-\hat{p}_2)=\max D$ and $\max(\hat{p}_1-\hat{p}_3) < \max D/2$). \textsuperscript{b}Original trial formula evaluated as descriptive historical reference.}
\label{tab:ist1}
\footnotesize
\setlength{\tabcolsep}{3.8pt}
\resizebox{\linewidth}{!}{\input{tables/tab1_ist1_nested}}
\end{table}

Contradiction severity was modest on average across the full cohort but substantial among affected individuals. For \texttt{HistGBDT}, mean $D$ was \istHgbMeanDAll{}\,pp across all \istEval{} patients, yet \istHgbMeanDStrict{}\,pp across the \istHgbStrictN{} patients with any strict contradiction ($D > 10^{-9}$); for \texttt{Mono-HistGBDT}, mean $D$ was \istMonoHgbMeanDAll{}\,pp overall and \istMonoHgbMeanDStrict{}\,pp across \istMonoHgbStrictN{} strict cases. Using a common decision threshold for narrower and broader events in \texttt{HistGBDT}, the narrower outcome crossed the threshold while the broader remained below it in \istHgbThreshTenN{} patients at $\tau=10\%$ and \istHgbThreshTwentyN{} patients at $\tau=20\%$ (overlapping sets; treatment decisions were unobserved).

\subsection{Isotonic projection: Tiny cohort changes conceal large individual revisions}

\begin{figure}[t]
\centering
\includegraphics[width=\linewidth]{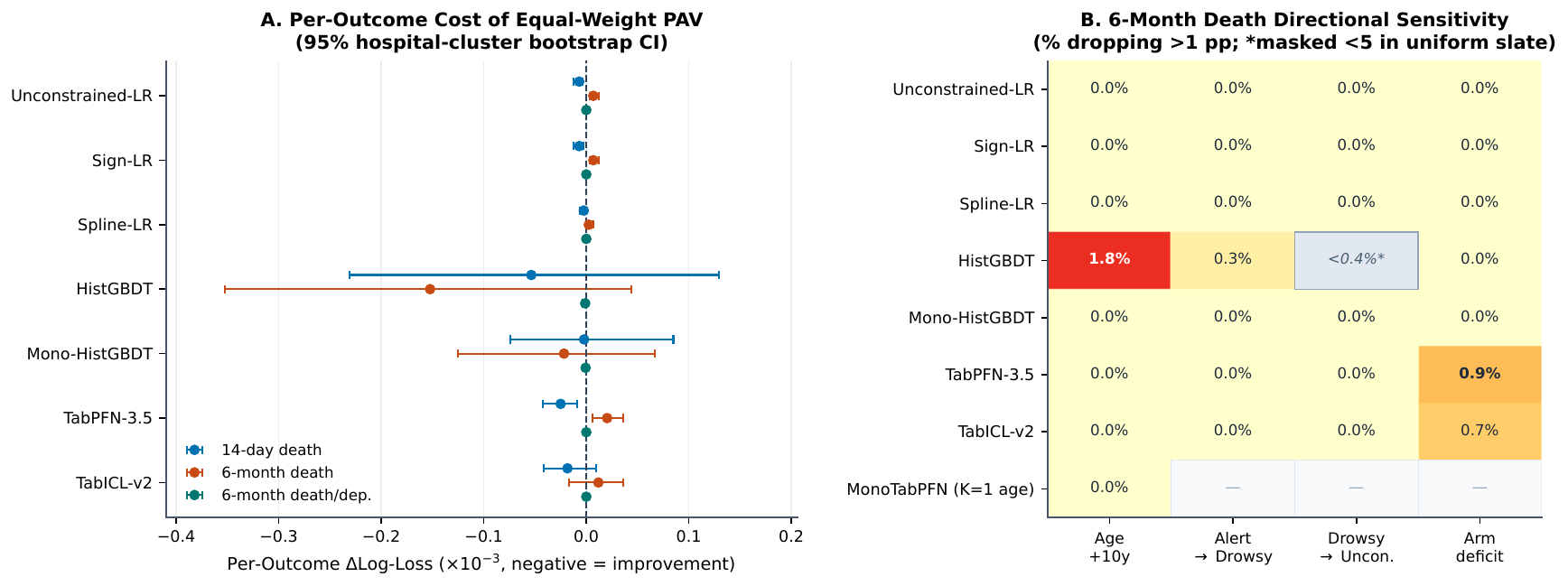}
\caption{Per-outcome PAV repair cost and secondary 6-month directional sensitivity in IST-1. \textbf{A}, Per-outcome $\Delta$Log-Loss ($\times 10^{-3}$) after equal-weight probability-scale PAV with 95\% hospital-cluster bootstrap CIs. \textbf{B}, Percentage of eligible patients whose predicted 6-month mortality dropped by $>1$\,pp under four single-feature perturbations; cells with 1--4 events are masked in uniform light slate without colour encoding of the suppressed count.}
\label{fig:ist1pav}
\end{figure}

Equal-weight probability-scale PAV eliminated 100\% of nested contradictions across all seven models. Across all 21 model--outcome pairs, cohort-level metrics barely moved (Figure~\ref{fig:ist1pav}A; full probability-scale and logit-scale changes in Table~\ref{tab:ist1pav}, Appendix~\ref{app:tables}): $\Delta\text{AUROC}$ ranged from \istPavDaurocMin{} (\texttt{TabPFN-3.5}, 6-month death) to \istPavDaurocMax{} (\texttt{HistGBDT}, 6-month death; largest absolute change \istPavDaurocAbsMax{}), and $\Delta\text{Log-Loss}$ ranged from \istPavDllMin{} to \istPavDllMax{} ($+2.03\times 10^{-5}$). Every point estimate lay two orders of magnitude inside the pre-specified tolerances ($\Delta\text{AUROC}\ge -0.005$, $\Delta\text{Log-Loss}\le +0.003$). Real clinical data also exhibited Proposition~\ref{prop:loss}'s individual-outcome trade-off: for \texttt{TabPFN-3.5}, PAV improved 14-day mortality log-loss ($-2.50\times 10^{-5}$, hospital 95\% CI $[-4.23, -0.86]\times 10^{-5}$) while slightly raising 6-month mortality log-loss ($+2.03\times 10^{-5}$, 95\% CI $[+0.62, +3.61]\times 10^{-5}$), yielding a negative summed change. For \texttt{HistGBDT}, PAV improved all three endpoints simultaneously. Logit-scale PAV produced nearly identical per-outcome shifts.

In sharp contrast to these negligible cohort deltas, individual risk revisions were clinically appreciable in the most discrepant patients. In a post-hoc descriptive check using the aggregate pair maxima, all four non-regression models satisfied $\max(\hat{p}_{14\text{d}} - \hat{p}_{6\text{m}}) = \max D$ and $\max(\hat{p}_{14\text{d}} - \hat{p}_{\text{DD6m}}) = 0 < \max D / 2$. Consequently, in each model's worst case, $\hat{p}_{\text{DD6m}}$ lay above the midpoint of the two mortality risks, so equal-weight PAV merged only $\hat{p}_{14\text{d}}$ and $\hat{p}_{6\text{m}}$ by exact $D/2$ each. Projection therefore lowered 14-day mortality and raised 6-month mortality by \istHgbMaxShift{}\,pp each for \texttt{HistGBDT}, \istMonoHgbMaxShift{}\,pp each for \texttt{Mono-HistGBDT}, \istPfnMaxShift{}\,pp each for \texttt{TabPFN-3.5}, and \istIclMaxShift{}\,pp each for \texttt{TabICL-v2} (Table~\ref{tab:ist1}).

\subsection{Known-truth simulation (Sim-1): Reversals persist in top-50 AUROC fits}

\begin{figure}[t]
\centering
\includegraphics[width=\linewidth]{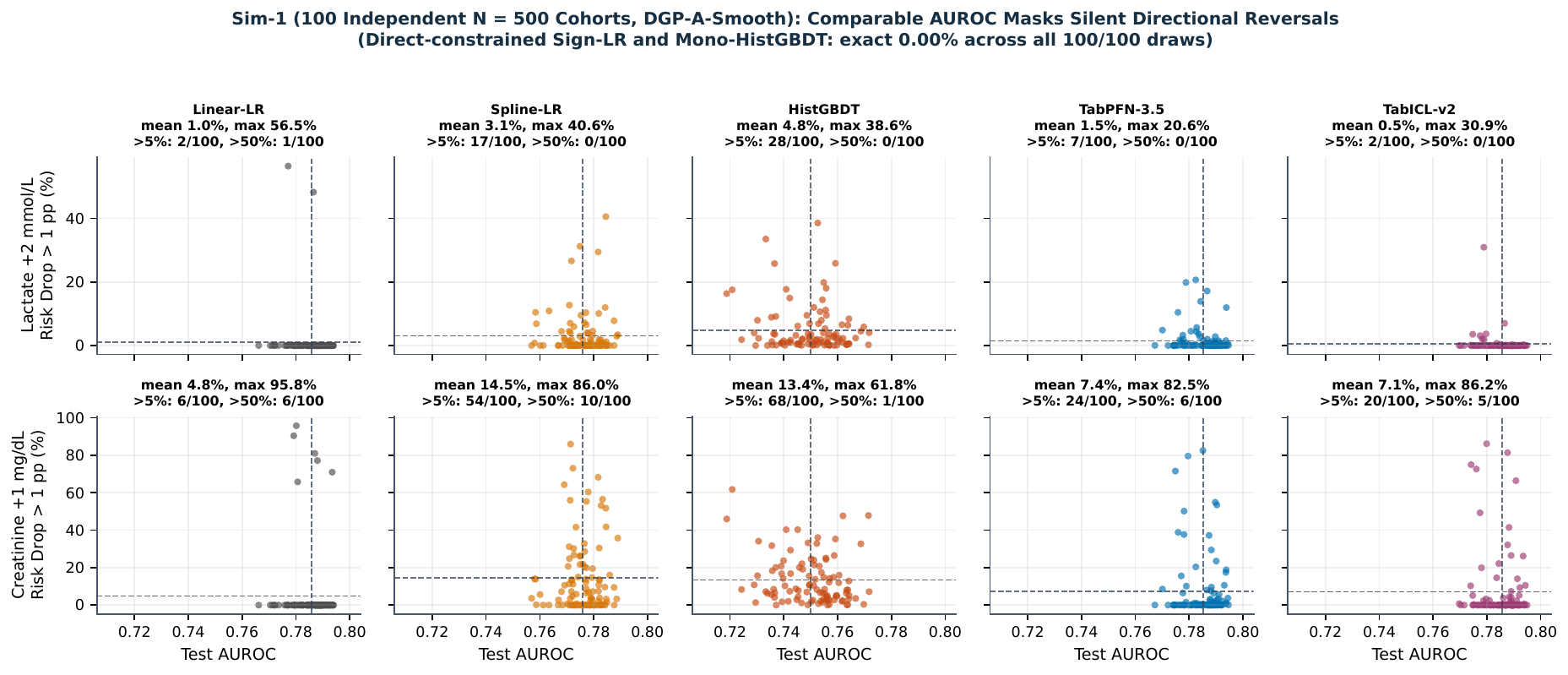}
\caption{Test AUROC versus directional reversal rate ($>1$\,pp) across \simOneDraws{} independent $N=500$ cohorts (\texttt{DGP-A-Smooth}). Dashed lines mark 100-draw means; full AUROC range is shown without clipping.}
\label{fig:sim1}
\end{figure}

To examine directional reversals when the true risk function is strictly monotonic everywhere, we evaluated \simOneDraws{} independent $N=500$ development cohorts from \texttt{DGP-A-Smooth} (Table~\ref{tab:sim1}, Figure~\ref{fig:sim1}). Across the five unconstrained learners, mean test AUROC spanned \simOneHgbAuc{} (\texttt{HistGBDT}) to \simOneLrAuc{} (\texttt{Linear-LR}), with \texttt{TabPFN-3.5} (\simOnePfnAuc{}) and \texttt{TabICL-v2} (\simOneIclAuc{}) closely matching linear regression.

\begin{table}[t]
\centering
\caption{Sim-1 across \simOneDraws{} independent $N=500$ cohorts (\texttt{DGP-A-Smooth}, $N_{\text{eval}}=2{,}000$). Top-50 counts are exploratory splits of each model's highest-AUROC half (50 fits). In \texttt{Linear-LR}, creatinine had a strictly negative slope in \simOneLrCreStrictDraws{}/100 fits and $>1$\,pp drops in \simOneLrCreGtOneDraws{}/100 fits; an exploratory matched-solver unconstrained L-BFGS-B control reduced creatinine $>1$\,pp reversals from 4.12\% to 0.00\% under sign bounds while attributing $\approx 92\%$ of the raw \texttt{Linear-LR} vs.\ \texttt{Sign-LR} ICI gap to solver and regularisation grid differences.}
\label{tab:sim1}
\footnotesize
\setlength{\tabcolsep}{4pt}
\resizebox{\linewidth}{!}{\input{tables/tab2_sim1}}
\end{table}

Reversal geometry differed sharply across model families on creatinine $+1$\,mg/dL. \texttt{Linear-LR} flipped sign globally and transparently: \simOneLrCreStrictDraws{}/100 fits had a strictly negative creatinine coefficient (\simOneLrCreGtOneDraws{}/100 produced $>1$\,pp drops, affecting up to \simOneLrCreMax{} of patients), while 92/100 fits had exact 0.00\% reversals. By contrast, flexible models suffered frequent \emph{localised} reversals. Fits with $>5\%$ of eligible patients reversing by $>1$\,pp occurred in \simOneSplCreGtFive{}/100 fits of \texttt{Spline-LR} and \simOneHgbCreGtFive{}/100 of \texttt{HistGBDT} (max \simOneHgbCreMax{}). They also occurred in \simOnePfnCreGtFive{}/100 fits of \texttt{TabPFN-3.5} (mean \simOnePfnCreMean{}, max \simOnePfnCreMax{}, \simOnePfnCreGtFifty{}/100 above 50\%) and \simOneIclCreGtFive{}/100 of \texttt{TabICL-v2} (mean \simOneIclCreMean{}, max \simOneIclCreMax{}, \simOneIclCreGtFifty{}/100 above 50\%). Restricting attention to each learner's top-50 AUROC fits (exploratory; Table~\ref{tab:sim1}, Figure~\ref{fig:top50} in Appendix~\ref{app:proofs}) did not eliminate reversals. Creatinine fits exceeding 5\% persisted in \simOneTopLrCre{}/50 (\texttt{Linear-LR}), \simOneTopSplCre{}/50 (\texttt{Spline-LR}), \simOneTopHgbCre{}/50 (\texttt{HistGBDT}), \simOneTopPfnCre{}/50 (\texttt{TabPFN-3.5}), and \simOneTopIclCre{}/50 (\texttt{TabICL-v2}). Direct-constrained \texttt{Sign-LR} and \texttt{Mono-HistGBDT} recorded exact 0.00\% reversals in all 100/100 cohorts.

To verify that TFM directional reversals were not artefacts of stochastic inference or row-order sensitivity, the inference-jitter negative control (\texttt{DGP-B-Complex}, $N=3{,}000$, $B=8$; Table~\ref{tab:op}, Appendix~\ref{app:tables}) showed exact 0.00\% decision flips on fixed fitted objects across all seven models. Under joint row permutation and seed variation, \texttt{TabPFN-3.5} (\opPfnJoint{}) and \texttt{TabICL-v2} (\opIclJoint{}) were roughly eight times more stable than early-stopped \texttt{HistGBDT} (\opHgbJoint{}) and \texttt{Mono-HistGBDT} (\opMonoHgbJoint{}), whereas context subsampling (3{,}000 of 10{,}000 rows) produced larger flips (\opPfnSub{} and \opIclSub{}) approaching independent-cohort sampling variability.

\subsection{Monotonic repair trade-offs under multi-organ interactions (Sim-2)}

\begin{figure}[t]
\centering
\includegraphics[width=\linewidth]{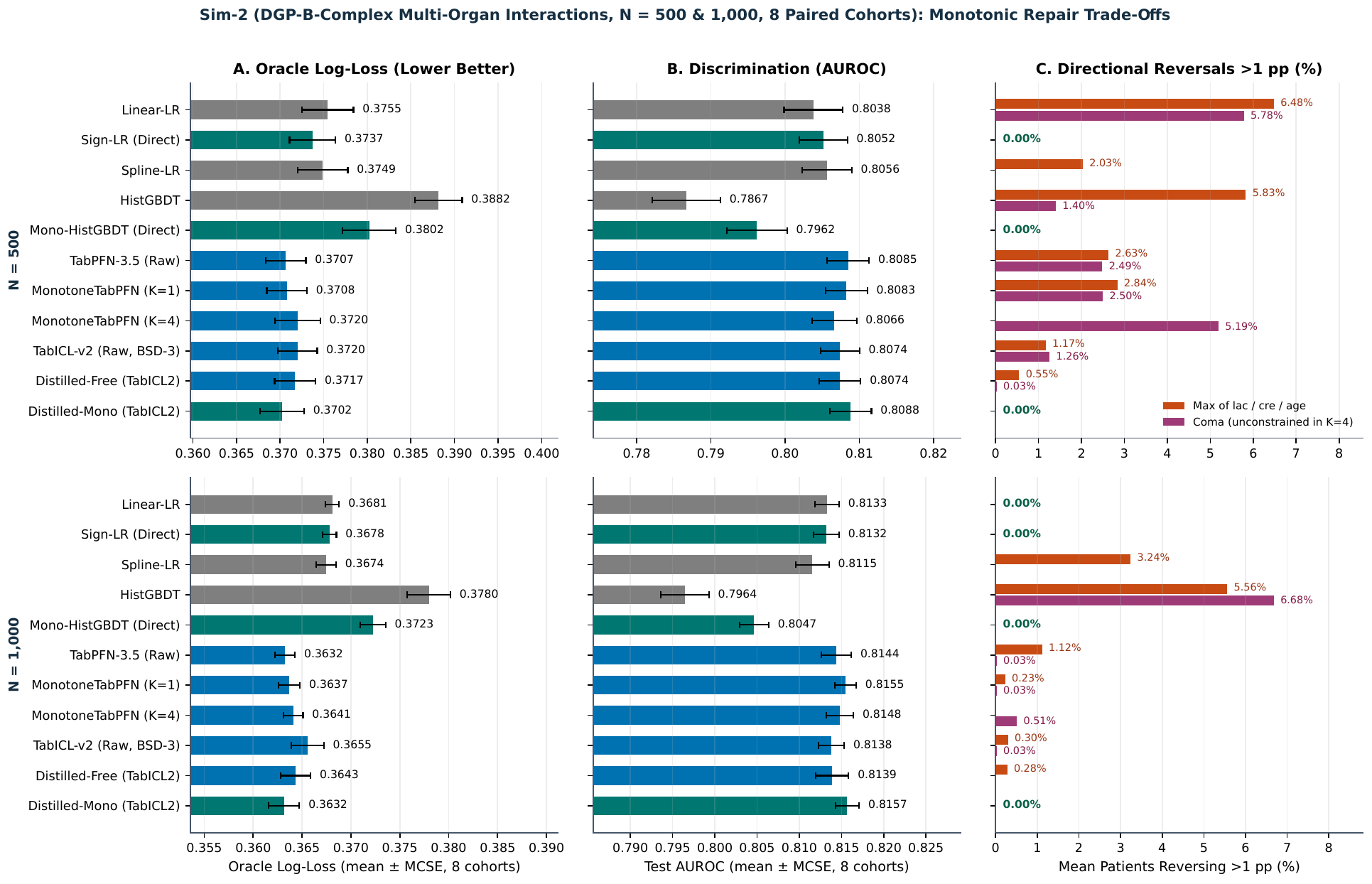}
\caption{Monotonic repair trade-offs on \texttt{DGP-B-Complex} at $N=500$ (top) and $N=1{,}000$ (bottom) across 8 paired cohorts. Panel~C separates tested continuous biomarkers (orange) from coma (plum), showing unconstrained coma reversals under $K=4$ additive \texttt{MonotoneTabPFN}.}
\label{fig:sim2}
\end{figure}

Under multi-organ threshold interactions (\texttt{DGP-B-Complex}, 8 paired cohorts each at $N=500$ and $N=1{,}000$; Figure~\ref{fig:sim2}, full numeric metrics in Table~\ref{tab:sim2}, Appendix~\ref{app:tables}), the three repair strategies exhibited distinct accuracy--coherence trade-offs:
\begin{itemize}
\item \textbf{Direct constraints:} \texttt{Sign-LR} eliminated all tested reversals with strong calibration ($\text{ICI}_{2/3}=0.0156$ at $N=500$, $0.0223$ at $N=1{,}000$). \texttt{Mono-HistGBDT} achieved 0.00\% reversals and improved AUROC over \texttt{HistGBDT} in 8/8 cohorts (\sTwoMhAucFive{} at $N=500$, \sTwoMhAucOneK{} at $N=1{,}000$), though absolute tree accuracy remained below the foundation models.
\item \textbf{Additive post-hoc \texttt{MonotoneTabPFN-3.5}:} Constraining one biomarker ($K=1$, lactate) preserved raw \texttt{TabPFN-3.5} accuracy (oracle log-loss $0.3708$ vs.\ $0.3707$ at $N=500$). Scaling to $K=4$ biomarkers degraded oracle log-loss by \sTwoMkFourOllDiffFive{} (\sTwoMkFourOllWinsFive{}/8 wins) at $N=500$ and \sTwoMkFourOllDiffOneK{} (\sTwoMkFourOllWinsOneK{}/8 wins) at $N=1{,}000$, consistent with its additive one-dimensional I-spline structure $f(x) = a(u) + \sum_{k=1}^K s_k[I_k(m_k;u) - I_k(r_k(u);u)]$, which cannot represent cross-feature interactions among constrained predictors. Unconstrained coma reversals rose from \sTwoPfnComaFive{} in raw \texttt{TabPFN-3.5} to \sTwoMkFourComaFive{} under $K=4$ at $N=500$.
\item \textbf{BSD-3 \texttt{TabICL-v2} distillation:} Across identical synthetic copula queries and teacher logits, adding monotonicity constraints (\texttt{Distilled-Mono} vs.\ \texttt{Distilled-Free}) improved oracle log-loss in \sTwoDmDfOllWinsFive{}/8 cohorts at $N=500$ (\sTwoDmDfOllFive{}) and \sTwoDmDfOllWinsOneK{}/8 at $N=1{,}000$ (\sTwoDmDfOllOneK{}), raised AUROC (\sTwoDmDfAucFive{} and \sTwoDmDfAucOneK{}), left $\text{ICI}_{2/3}$ nearly unchanged, and eliminated all tested reversals. Omitting training-set intercept recalibration (\texttt{NoRecal}) degraded $\text{ICI}_{2/3}$ ($0.0185 \to 0.0252$ at $N=500$; $0.0233 \to 0.0332$ at $N=1{,}000$). While encouraging across these eight paired cohorts, broader generalisation requires evaluation beyond one synthetic generator.
\end{itemize}

\section{Discussion}

A clinical risk system can behave monotonically under every tested predictor worsening and still give the same patient incompatible probabilities across nested outcomes. In IST-1, monotone gradient-boosted trees passed all 12 directional checks yet predicted a narrower outcome $>1$\,pp higher than a broader outcome in \istMonoHgbGtOneN{} patients (up to \istMonoHgbMaxD{}\,pp). Unconstrained trees produced \istHgbGtOneN{} incompatible cases (up to \istHgbMaxD{}\,pp), and both tabular foundation models showed double-digit contradictions despite achieving the highest cohort AUROCs. Equal-weight isotonic projection resolved every ordering violation while changing cohort AUROC by at most \istPavDaurocAbsMax{}, yet in the most discrepant unconstrained-tree patient it moved each mortality probability by \istHgbMaxShift{}\,pp. Aggregate cohort metrics therefore gave almost no warning of how much individual risks had to move to become logically consistent.

Our findings clarify why directional monotonicity and nested-outcome ordering require complementary checks and how their mechanisms differ across learners. In IST-1, unconstrained trees reversed even on dominant predictors such as age (\istHgbAgeFourteen{} dropping $>1$\,pp on 14-day mortality) because unregularised piecewise-constant splits create local non-monotone pockets in sparse covariate regions. By contrast, in-context TFMs preserved monotonic direction on strong main effects (age and consciousness) yet still reversed locally on \texttt{add\_arm\_deficit}, where weaker effects are heavily collinear with stroke syndrome indicators. Enforcing feature-level monotonicity in \texttt{Mono-HistGBDT} removed all 12 directional reversals and acted as beneficial structural regularisation, improving AUROC, log-loss, Brier score and ICI across all three endpoints. Because separate endpoint models remain uncoupled, however, feature monotonicity cannot guarantee probability nesting across outcomes. Conversely, equal-weight PAV enforces nested outcome ordering across endpoints; by Proposition~\ref{prop:iso}, it preserves a shared monotone direction across outcomes, though it need not remove pre-existing within-outcome directional reversals. Combining structural monotonicity during training with row-wise isotonic projection therefore provides a mathematically coherent two-stage safeguard when separate endpoint models are used.

A natural question is why separate binary models should be reconciled post hoc rather than replaced by a joint model. When designing a new prediction system from scratch, investigators can model four mutually exclusive states jointly via multinomial or ordinal models \cite{edlinger2022}: 14-day death, death between 14 days and 6 months, 6-month survival with dependency, and 6-month independent survival. Summing those state probabilities yields cumulative nested risks that obey ordering by construction. We do not claim that separate fitting plus projection outperforms joint modelling. Rather, deployed clinical systems frequently assemble separately trained models across horizons or clinical services (including legacy formulas or distinct institutional models), where direct ordering audits and isotonic projection remain independently useful. Even then, projection enforces logical consistency without identifying which of the two discordant raw estimates was closer to the true risk.

For tabular foundation models, operational jitter is not the main barrier: fixed-object repeats were exact (0.00\% flips) and seed or row-order variability was roughly one-eighth that of early-stopped trees. The deeper limitation is enforcing multi-feature monotonicity without losing cross-feature interactions. Official \texttt{MonotoneTabPFN-3.5} preserved accuracy for a single constrained biomarker ($K=1$, confirmed in both Sim-2 and IST-1), but its additive one-dimensional I-spline form lost oracle log-loss under multi-organ interactions at $K=4$, left unconstrained coma exposed, and required up to $1+16K$ constructed input rows per patient. Where model licences allow distillation (as in BSD-3 \texttt{TabICL-v2}), monotone distillation paired with intercept recalibration eliminated reversals in simulation, though faithful synthesis of mixed clinical schemas warrants dedicated study before clinical deployment.

\paragraph{Limitations.}
First, our clinical validation rests on one historical stroke trial (IST-1, 1991--1995-03 window) under a retrospective temporal split rather than prospective use; external validation in contemporary cohorts and non-stroke settings remains necessary. Second, nested contradiction rates in IST-1 were modest ($\le\istHgbGtOne{}$), reflecting the large development sample (\istTrain{}) and strong predictors; smaller cohorts or denser time horizons (such as 7-, 14-, 30- and 90-day mortality) may exhibit higher rates. Third, same-threshold discordance (\istHgbThreshTenN{} patients at 10\% and \istHgbThreshTwentyN{} at 20\% for unconstrained trees) quantifies risk-classification conflict rather than observed treatment changes or clinical harm. Fourth, observational single-feature perturbations probe model behaviour rather than causal effects, because clinical covariates can reflect confounding or selection. Fifth, simulated reversal frequencies depend on the chosen data-generating process, sample size, correlation structure, and perturbation step; our within-model top-50 AUROC split was exploratory, and the $D/2$ max-case shift was a post-hoc descriptive calculation from aggregate pair maxima.

\paragraph{Conclusion.}
Passing directional predictor checks and achieving high cohort AUROC do not guarantee compatible risk probabilities across nested clinical outcomes for the same patient. Small cohort-level changes after isotonic projection can obscure large individual risk revisions. Clinical prediction systems reporting multiple nested outcomes should pair routine discrimination and calibration reporting with direct within-patient directional and nested-outcome coherence checks.

\section*{Declarations}

\paragraph{Data and code availability.}
Analysis code, pre-specified analysis plans, and disclosure-masked summary tables reproducing all manuscript tables and figures will be released in a public repository upon publication; raw patient records and unmasked small-cell summaries are not redistributed. The International Stroke Trial database (version 2) is available from the University of Edinburgh DataShare (doi:10.7488/ds/104) under the Open Data Commons Attribution License; we do not redistribute it. This work contains information from the International Stroke Trial database, which is made available under the ODC Attribution License.

\paragraph{Ethics.}
This study used anonymised, publicly available trial data and simulated cohorts, and involved no contact with participants.

\paragraph{Use of AI.}
Gemini 4 models (Google), used through Antigravity, assisted with the analysis code, figure generation, and drafting and revising this manuscript under the authors' direction. GPT-6 models (OpenAI), used through Codex, assisted with independent pre-analysis methodological checks and manuscript review under the authors' direction. The authors checked the results and take full responsibility for the content.

\paragraph{Acknowledgements.}
We thank the International Stroke Trial Collaborative Group for making the trial's data public.

\paragraph{Competing interests.}
The authors declare no competing interests.

\paragraph{Funding.}
This work received no specific funding.

\clearpage
\appendix
\setcounter{table}{0}\renewcommand{\thetable}{S\arabic{table}}
\setcounter{figure}{0}\renewcommand{\thefigure}{S\arabic{figure}}
\section{Supplementary Tables}
\label{app:tables}

\begin{table}[htbp]
\centering
\caption{Operational reproducibility decomposition on \texttt{DGP-B-Complex} ($N=3{,}000$, $B=8$ replicates): mean pairwise decision-flip rate at risk threshold $\tau=0.20$.}
\label{tab:op}
\footnotesize
\input{tables/tabS1_op_decomp}
\end{table}

\begin{table}[htbp]
\centering
\caption{Sim-2 head-to-head monotonic repair on \texttt{DGP-B-Complex} (8 paired cohorts per sample size). Bio max ($>1$\,pp) gives the largest mean reversal rate among tested continuous biomarkers (lactate $+2$, creatinine $+1$, age $+10$); Coma ($>1$\,pp) is listed separately because \textsuperscript{*}\texttt{MonotoneTabPFN (K=4)} constrained age, systolic BP drop, creatinine and lactate while leaving coma unconstrained.}
\label{tab:sim2}
\footnotesize
\setlength{\tabcolsep}{4.5pt}
\resizebox{\linewidth}{!}{\input{tables/tabS2_sim2}}
\end{table}

\clearpage
\begin{table}[htbp]
\centering
\caption{Per-outcome absolute-risk and calibration changes in IST-1 (\istEval{} evaluation patients, \istHospEval{} hospitals) after equal-weight probability-scale PAV projection (primary) and logit-scale PAV (sensitivity). Negative $\Delta$LL and $\Delta$ICI denote improvement.}
\label{tab:ist1pav}
\footnotesize
\setlength{\tabcolsep}{3.5pt}
\resizebox{\linewidth}{!}{\input{tables/tabS3_ist1_pav}}
\end{table}

\begin{table}[htbp]
\centering
\caption{Secondary observational directional sensitivity in IST-1: percentage of eligible evaluation patients whose predicted risk dropped by $>1$\,pp under four single-feature perturbations (Age $+10$y, $n=\istAgeN{}$; Alert$\to$Drowsy, $n=\istAlertN{}$; Drowsy$\to$Unconscious, $n=\istDrowsyN{}$; Arm deficit with \texttt{n\_unassessable}$=0$, $n=\istArmN{}$). Cells with 1--4 events are masked as $<5/n$.}
\label{tab:ist1dir}
\footnotesize
\setlength{\tabcolsep}{5pt}
\input{tables/tabS4_ist1_dir}
\end{table}

\clearpage
\section{Proofs and Exploratory Top-50 AUROC Split}
\label{app:proofs}

\begin{proof}[Proof of Proposition~\ref{prop:loss}]
Each PAV pooling step merges two adjacent blocks with predictions $a > b$, positive weights $w$ and $1-w$, and observed label means $u \le v$ (from $Y_1 \le Y_2 \le Y_3$), replacing both predictions by $m = wa + (1-w)b$. Let $q = wu + (1-w)v$ denote the pooled label mean. Replacing $(u,v)$ with $(q,q)$ at fixed $(a,b)$ lowers weighted log-loss by $w(1-w)(v-u)[\operatorname{logit}(a)-\operatorname{logit}(b)] \ge 0$ and weighted Brier score by $2w(1-w)(v-u)(a-b) \ge 0$. By convexity of both losses in $p$, moving $(a,b)$ to $m$ at common target $q$ cannot increase loss; once predictions match, restoring $(u,v)$ leaves the weighted sum unchanged. Repeating over all merges proves the summed bound (cf.\ \cite{jordan2022}). Conversely, for $(Y_1,Y_2,Y_3)=(1,1,1)$ and $(\hat{p}_1,\hat{p}_2,\hat{p}_3)=(0.4,0.2,0.7)$, PAV outputs $(0.3,0.3,0.7)$, strictly raising $\ell(\cdot, Y_1)$ while lowering the sum.
\end{proof}

\begin{proof}[Proof of Proposition~\ref{prop:iso}]
By the min--max characterisation of equal-weight isotonic regression \cite{barlow1972,nemeth2016}, each projected coordinate admits the closed form
\[
  \tilde{p}_k = \min_{b \ge k} \max_{a \le k} \frac{1}{b - a + 1} \sum_{j=a}^{b} \hat{p}_j, \qquad k \in \{1, 2, 3\}.
\]
Every block average is non-decreasing in each argument $\hat{p}_j$, and taking maxima and minima preserves monotonicity. Hence $\hat{p}_k(x') \ge \hat{p}_k(x)$ for all $k$ implies $\tilde{p}_k(x') \ge \tilde{p}_k(x)$ for all $k$. Conversely, pre-existing directional reversals need not remain unchanged: if $\hat{p}(x) = (0.30, 0.10, 0.60)$ and $\hat{p}(x') = (0.25, 0.25, 0.70)$, raw $\hat{p}_1$ drops by $0.05$, yet equal-weight PAV yields $\tilde{p}(x) = (0.20, 0.20, 0.60)$ and $\tilde{p}(x') = (0.25, 0.25, 0.70)$, reversing the sign of the first-coordinate change to $+0.05$.
\end{proof}

\begin{figure}[htbp]
\centering
\includegraphics[width=0.92\linewidth]{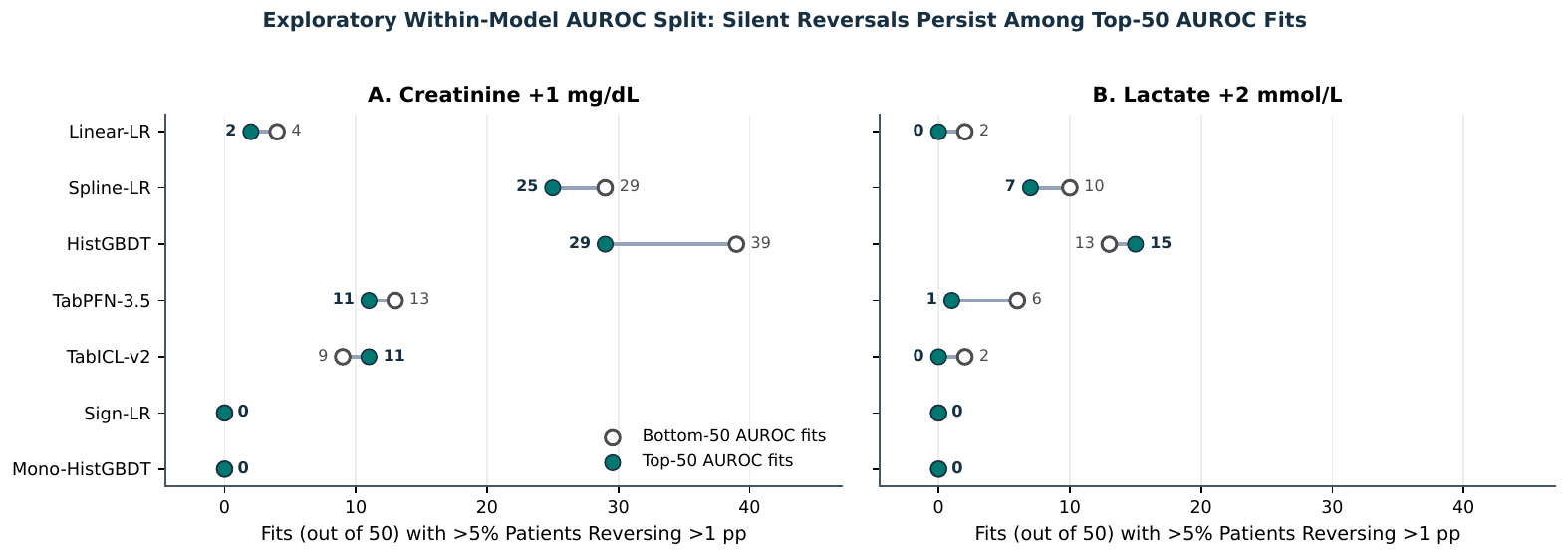}
\caption{Exploratory within-model split of the 100 Sim-1 fits into top-50 and bottom-50 fits by test AUROC. Points count fits (out of 50) in which $>5\%$ of eligible patients experienced a risk drop exceeding 1\,pp.}
\label{fig:top50}
\end{figure}

\end{document}

%% file: numbers.tex
\newcommand{\simOneDraws}{100}
\newcommand{\simOneLrAuc}{0.7858}

\newcommand{\simOnePfnAuc}{0.7853}
\newcommand{\simOneIclAuc}{0.7856}
\newcommand{\simOneHgbAuc}{0.7500}

\newcommand{\simOneLrCreMax}{95.8\%}
\newcommand{\simOneLrCreStrictDraws}{8}
\newcommand{\simOneLrCreGtOneDraws}{6}
\newcommand{\simOneSplCreGtFive}{54}
\newcommand{\simOneHgbCreGtFive}{68}
\newcommand{\simOneHgbCreMax}{61.8\%}
\newcommand{\simOnePfnCreMean}{7.41\%}
\newcommand{\simOnePfnCreMax}{82.5\%}
\newcommand{\simOnePfnCreGtFive}{24}
\newcommand{\simOnePfnCreGtFifty}{6}
\newcommand{\simOneIclCreMean}{7.07\%}
\newcommand{\simOneIclCreMax}{86.2\%}
\newcommand{\simOneIclCreGtFive}{20}
\newcommand{\simOneIclCreGtFifty}{5}
\newcommand{\simOneTopLrCre}{2}
\newcommand{\simOneTopSplCre}{25}
\newcommand{\simOneTopHgbCre}{29}
\newcommand{\simOneTopPfnCre}{11}
\newcommand{\simOneTopIclCre}{11}

\newcommand{\opPfnJoint}{0.59\%}
\newcommand{\opIclJoint}{0.67\%}
\newcommand{\opHgbJoint}{5.11\%}
\newcommand{\opMonoHgbJoint}{4.63\%}
\newcommand{\opPfnSub}{5.35\%}
\newcommand{\opIclSub}{5.07\%}
\newcommand{\sTwoPfnComaFive}{2.49\%}
\newcommand{\sTwoMkFourComaFive}{5.19\%}
\newcommand{\sTwoMkFourOllDiffFive}{+0.0014}
\newcommand{\sTwoMkFourOllWinsFive}{2}
\newcommand{\sTwoMkFourOllDiffOneK}{+0.0009}
\newcommand{\sTwoMkFourOllWinsOneK}{1}
\newcommand{\sTwoDmDfAucFive}{+0.0014}
\newcommand{\sTwoDmDfOllFive}{$-$0.0015}
\newcommand{\sTwoDmDfOllWinsFive}{8}

\newcommand{\sTwoDmDfAucOneK}{+0.0018}
\newcommand{\sTwoDmDfOllOneK}{$-$0.0012}
\newcommand{\sTwoDmDfOllWinsOneK}{8}

\newcommand{\sTwoMhAucFive}{+0.0095}
\newcommand{\sTwoMhAucOneK}{+0.0082}
\newcommand{\istTotal}{19{,}435}

\newcommand{\istWindow}{11{,}749}
\newcommand{\istIncomp}{42}
\newcommand{\istComplete}{11{,}707}
\newcommand{\istTrain}{4{,}217}
\newcommand{\istEval}{7{,}490}
\newcommand{\istHospEval}{365}
\newcommand{\istEvFourteen}{690}
\newcommand{\istEvSix}{1{,}649}
\newcommand{\istEvDD}{4{,}703}
\newcommand{\istHgbGtOne}{1.09\%}
\newcommand{\istHgbGtOneN}{82}
\newcommand{\istHgbGtOneCi}{[0.88, 1.35]\%}

\newcommand{\istHgbStrictN}{129}
\newcommand{\istHgbMaxD}{20.19}
\newcommand{\istHgbMaxShift}{10.10}
\newcommand{\istHgbMeanDAll}{0.056}
\newcommand{\istHgbMeanDStrict}{3.26}
\newcommand{\istHgbThreshTenN}{8}
\newcommand{\istHgbThreshTwentyN}{6}
\newcommand{\istMonoHgbGtOne}{0.48\%}
\newcommand{\istMonoHgbGtOneN}{36}
\newcommand{\istMonoHgbGtOneCi}{[0.33, 0.64]\%}
\newcommand{\istMonoHgbStrictN}{69}
\newcommand{\istMonoHgbMaxD}{12.37}
\newcommand{\istMonoHgbMaxShift}{6.19}
\newcommand{\istMonoHgbMeanDAll}{0.021}
\newcommand{\istMonoHgbMeanDStrict}{2.26}
\newcommand{\istPfnGtOne}{0.19\%}
\newcommand{\istPfnGtOneN}{14}
\newcommand{\istPfnGtOneCi}{[0.09, 0.29]\%}
\newcommand{\istPfnMaxD}{4.12}
\newcommand{\istPfnMaxShift}{2.06}
\newcommand{\istIclGtOne}{0.27\%}
\newcommand{\istIclGtOneN}{20}
\newcommand{\istIclGtOneCi}{[0.17, 0.40]\%}
\newcommand{\istIclMaxD}{3.56}
\newcommand{\istIclMaxShift}{1.78}
\newcommand{\istRefGtOne}{0.15\%}
\newcommand{\istRefGtOneN}{11}
\newcommand{\istRefMaxD}{3.41}

\newcommand{\istLrGtOneMasked}{$<$0.07\% ($<$5)}
\newcommand{\istPavDaurocMin}{$-$0.000031}
\newcommand{\istPavDaurocMax}{+0.000280}
\newcommand{\istPavDaurocAbsMax}{0.00028}
\newcommand{\istPavDllMin}{$-$0.000152}
\newcommand{\istPavDllMax}{+0.000020}
\newcommand{\istPfnAucFourteen}{0.8076}
\newcommand{\istPfnAucSix}{0.7956}
\newcommand{\istPfnAucDD}{0.8034}
\newcommand{\istIclAucDD}{0.8036}
\newcommand{\istMtPfnAucSix}{0.7956}
\newcommand{\istHgbAgeFourteen}{5.29\%}
\newcommand{\istHgbAgeFourteenMin}{14.89}

\newcommand{\istHgbArmDD}{2.92\%}
\newcommand{\istPfnArmSix}{0.85\%}
\newcommand{\istIclArmDD}{1.58\%}
\newcommand{\istHgbAucFourteen}{0.7870}
\newcommand{\istMonoHgbAucFourteen}{0.7919}
\newcommand{\istHgbLlFourteen}{0.2620}
\newcommand{\istMonoHgbLlFourteen}{0.2586}
\newcommand{\istArmN}{823}
\newcommand{\istAgeN}{7{,}293}
\newcommand{\istAlertN}{5{,}760}
\newcommand{\istDrowsyN}{1{,}628}

%% file: tables/tab1_ist1_nested.tex
\begin{tabular}{lcccccccc}
\toprule
 & \multicolumn{3}{c}{Raw AUROC} & Strict $D>0$ & \multicolumn{2}{c}{Primary $D>1$ pp} & Max $D$ & Max-case \\
\cmidrule(lr){2-4}\cmidrule(lr){6-7}
Model & 14d & 6m & 6m D/D & Rate ($n$) & Rate ($n$) & Hospital 95\% CI & (pp) & shift\textsuperscript{a} (pp) \\
\midrule
Unconstrained-LR & 0.8047 & 0.7936 & 0.8018 & 0.56\% (42) & $<$0.07\% ($<$5) & -- & -- & -- \\
Sign-LR & 0.8047 & 0.7936 & 0.8018 & 0.56\% (42) & $<$0.07\% ($<$5) & -- & -- & -- \\
Spline-LR & 0.8048 & 0.7956 & 0.8027 & 0.09\% (7) & $<$0.07\% ($<$5) & -- & -- & -- \\
\textbf{HistGBDT} & 0.7870 & 0.7816 & 0.7936 & 1.72\% (129) & 1.09\% (82) & [0.88, 1.35]\% & 20.19 & 10.10 \\
\textbf{Mono-HistGBDT} & 0.7919 & 0.7835 & 0.7944 & 0.92\% (69) & 0.48\% (36) & [0.33, 0.64]\% & 12.37 & 6.19 \\
TabPFN-3.5 & 0.8076 & 0.7956 & 0.8034 & 0.36\% (27) & 0.19\% (14) & [0.09, 0.29]\% & 4.12 & 2.06 \\
TabICL-v2 & 0.8049 & 0.7953 & 0.8036 & 0.55\% (41) & 0.27\% (20) & [0.17, 0.40]\% & 3.56 & 1.78 \\
\midrule
IST Trial Ref\textsuperscript{b} & 0.8027 & 0.7951 & 0.7931 & 0.72\% (54) & 0.15\% (11) & -- & 3.41 & 1.70 \\
\bottomrule
\end{tabular}

%% file: tables/tab2_sim1.tex
\begin{tabular}{lccccccc}
\toprule
 & & & & \multicolumn{2}{c}{Lactate $+2$ mmol/L ($>$1 pp)} & \multicolumn{2}{c}{Creatinine $+1$ mg/dL ($>$1 pp)} \\
\cmidrule(lr){5-6}\cmidrule(lr){7-8}
Model & AUROC & Log-Loss & ICI$_{2/3}$ & Mean / Max & $>$5\% (Top-50) & Mean / Max & $>$5\% / $>$50\% (Top-50) \\
\midrule
Linear-LR & 0.7858 & 0.4910 & 0.0251 & 1.05\% / 56.5\% & 2/100 (0/50) & 4.81\% / 95.8\% & 6 / 6 (2/50) \\
\textbf{Sign-LR} & 0.7862 & 0.4897 & 0.0205 & 0.00\% / 0.0\% & 0/100 (0/50) & 0.00\% / 0.0\% & 0 / 0 (0/50) \\
Spline-LR & 0.7760 & 0.5032 & 0.0257 & 3.07\% / 40.6\% & 17/100 (7/50) & 14.49\% / 86.0\% & 54 / 10 (25/50) \\
HistGBDT & 0.7500 & 0.5222 & 0.0274 & 4.81\% / 38.6\% & 28/100 (15/50) & 13.43\% / 61.8\% & 68 / 1 (29/50) \\
\textbf{Mono-HistGBDT} & 0.7630 & 0.5133 & 0.0296 & 0.00\% / 0.0\% & 0/100 (0/50) & 0.00\% / 0.0\% & 0 / 0 (0/50) \\
TabPFN-3.5 & 0.7853 & 0.4907 & 0.0204 & 1.48\% / 20.6\% & 7/100 (1/50) & 7.41\% / 82.5\% & 24 / 6 (11/50) \\
TabICL-v2 & 0.7856 & 0.4904 & 0.0215 & 0.54\% / 30.9\% & 2/100 (0/50) & 7.07\% / 86.2\% & 20 / 5 (11/50) \\
\bottomrule
\end{tabular}

%% file: tables/tabS1_op_decomp.tex
\begin{tabular}{lcccccc}
\toprule
Model & Fixed repeat & Row order & Seed only & Order + seed & 3k of 10k & Indep. 3k \\
\midrule
Linear-LR & 0.00\% & 0.00\% & 0.00\% & 0.00\% & 3.85\% & 4.73\% \\
Sign-LR & 0.00\% & 0.17\% & 0.10\% & 0.21\% & 3.86\% & 4.66\% \\
Spline-LR & 0.00\% & 0.59\% & 0.00\% & 0.59\% & 4.59\% & 6.66\% \\
HistGBDT & 0.00\% & 5.58\% & 5.37\% & 5.11\% & 9.44\% & 10.75\% \\
Mono-HistGBDT & 0.00\% & 4.50\% & 4.72\% & 4.63\% & 8.16\% & 8.55\% \\
TabPFN-3.5 & 0.00\% & 0.07\% & 0.60\% & 0.59\% & 5.35\% & 6.36\% \\
TabICL-v2 & 0.00\% & 0.04\% & 0.65\% & 0.67\% & 5.07\% & 6.50\% \\
\bottomrule
\end{tabular}

%% file: tables/tabS2_sim2.tex
\begin{tabular}{rlcccccc}
\toprule
$N$ & Arm & AUROC & Log-Loss & Oracle LL & ICI$_{2/3}$ & Bio max ($>$1 pp) & Coma ($>$1 pp) \\
\midrule
500 & Linear-LR & 0.8038 & 0.3943 & 0.3755 & 0.0186 & 6.48\% & 5.78\% \\
 & \textbf{Sign-LR (Direct)} & 0.8052 & 0.3921 & 0.3737 & 0.0156 & 0.00\% & 0.00\% \\
 & Spline-LR & 0.8056 & 0.3941 & 0.3749 & 0.0171 & 2.03\% & 0.00\% \\
 & HistGBDT & 0.7867 & 0.4117 & 0.3882 & 0.0255 & 5.83\% & 1.40\% \\
 & \textbf{Mono-HistGBDT (Direct)} & 0.7962 & 0.4049 & 0.3802 & 0.0241 & 0.00\% & 0.00\% \\
 & TabPFN-3.5 (Raw) & 0.8085 & 0.3908 & 0.3707 & 0.0181 & 2.63\% & 2.49\% \\
 & MonotoneTabPFN (K=1, lac) & 0.8083 & 0.3910 & 0.3708 & 0.0180 & 2.84\% & 2.50\% \\
 & MonotoneTabPFN (K=4, bio)* & 0.8066 & 0.3929 & 0.3720 & 0.0173 & 0.00\% & 5.19\% \\
 & TabICL-v2 (Raw, BSD-3) & 0.8074 & 0.3950 & 0.3720 & 0.0245 & 1.17\% & 1.26\% \\
 & Distilled-Free (TabICL2) & 0.8074 & 0.3934 & 0.3717 & 0.0184 & 0.55\% & 0.03\% \\
 & \textbf{Distilled-Mono (TabICL2)} & 0.8088 & 0.3922 & 0.3702 & 0.0185 & 0.00\% & 0.00\% \\
 & Distilled-Mono (NoRecal) & 0.8088 & 0.3944 & 0.3702 & 0.0252 & 0.00\% & 0.00\% \\
\midrule
1{,}000 & Linear-LR & 0.8133 & 0.3868 & 0.3681 & 0.0236 & 0.00\% & 0.00\% \\
 & \textbf{Sign-LR (Direct)} & 0.8132 & 0.3867 & 0.3678 & 0.0223 & 0.00\% & 0.00\% \\
 & Spline-LR & 0.8115 & 0.3893 & 0.3674 & 0.0210 & 3.24\% & 0.00\% \\
 & HistGBDT & 0.7964 & 0.4057 & 0.3780 & 0.0299 & 5.56\% & 6.68\% \\
 & \textbf{Mono-HistGBDT (Direct)} & 0.8047 & 0.3990 & 0.3723 & 0.0276 & 0.00\% & 0.00\% \\
 & TabPFN-3.5 (Raw) & 0.8144 & 0.3858 & 0.3632 & 0.0231 & 1.12\% & 0.03\% \\
 & MonotoneTabPFN (K=1, lac) & 0.8155 & 0.3855 & 0.3637 & 0.0249 & 0.23\% & 0.03\% \\
 & MonotoneTabPFN (K=4, bio)* & 0.8148 & 0.3865 & 0.3641 & 0.0232 & 0.00\% & 0.51\% \\
 & TabICL-v2 (Raw, BSD-3) & 0.8138 & 0.3910 & 0.3655 & 0.0316 & 0.30\% & 0.03\% \\
 & Distilled-Free (TabICL2) & 0.8139 & 0.3884 & 0.3643 & 0.0232 & 0.28\% & 0.00\% \\
 & \textbf{Distilled-Mono (TabICL2)} & 0.8157 & 0.3870 & 0.3632 & 0.0233 & 0.00\% & 0.00\% \\
 & Distilled-Mono (NoRecal) & 0.8157 & 0.3903 & 0.3643 & 0.0332 & 0.00\% & 0.00\% \\
\bottomrule
\end{tabular}

%% file: tables/tabS3_ist1_pav.tex
\begin{tabular}{llcccccc}
\toprule
Model & Outcome & Raw LL & $\Delta$LL (Prob PAV) & Hospital 95\% CI ($\times 10^{-4}$) & $\Delta$LL (Logit PAV) & $\Delta$AUROC & $\Delta$ICI$_{2/3}$ \\
\midrule
Unconstrained-LR & 14d death & 0.2537 & $-$0.00001 & [$-$0.12, $-$0.03] & $-$0.00001 & +0.00001 & $-$0.00001 \\
 & 6m death & 0.4269 & +0.00001 & [+0.03, +0.12] & +0.00001 & 0.00000 & +0.00001 \\
 & 6m death/dep. & 0.5228 & 0.00000 & [+0.00, +0.00] & 0.00000 & 0.00000 & 0.00000 \\
\midrule
Sign-LR & 14d death & 0.2537 & $-$0.00001 & [$-$0.13, $-$0.03] & $-$0.00001 & +0.00001 & $-$0.00001 \\
 & 6m death & 0.4269 & +0.00001 & [+0.03, +0.12] & +0.00001 & 0.00000 & +0.00001 \\
 & 6m death/dep. & 0.5228 & 0.00000 & [+0.00, +0.00] & 0.00000 & 0.00000 & 0.00000 \\
\midrule
Spline-LR & 14d death & 0.2540 & 0.00000 & [$-$0.07, $-$0.00] & 0.00000 & +0.00001 & 0.00000 \\
 & 6m death & 0.4261 & 0.00000 & [+0.00, +0.07] & 0.00000 & 0.00000 & 0.00000 \\
 & 6m death/dep. & 0.5209 & 0.00000 & [+0.00, +0.00] & 0.00000 & 0.00000 & 0.00000 \\
\midrule
HistGBDT & 14d death & 0.2620 & $-$0.00005 & [$-$2.31, +1.29] & $-$0.00005 & +0.00002 & 0.00000 \\
 & 6m death & 0.4361 & $-$0.00015 & [$-$3.52, +0.44] & $-$0.00015 & +0.00028 & $-$0.00005 \\
 & 6m death/dep. & 0.5308 & 0.00000 & [$-$0.03, +0.00] & 0.00000 & 0.00000 & 0.00000 \\
\midrule
Mono-HistGBDT & 14d death & 0.2586 & 0.00000 & [$-$0.74, +0.85] & 0.00000 & +0.00002 & $-$0.00001 \\
 & 6m death & 0.4352 & $-$0.00002 & [$-$1.25, +0.67] & $-$0.00002 & +0.00004 & $-$0.00002 \\
 & 6m death/dep. & 0.5296 & 0.00000 & [$-$0.02, $-$0.00] & 0.00000 & 0.00000 & 0.00000 \\
\midrule
TabPFN-3.5 & 14d death & 0.2516 & $-$0.00003 & [$-$0.42, $-$0.09] & $-$0.00003 & +0.00006 & $-$0.00002 \\
 & 6m death & 0.4252 & +0.00002 & [+0.06, +0.36] & +0.00002 & $-$0.00003 & +0.00004 \\
 & 6m death/dep. & 0.5201 & 0.00000 & [+0.00, +0.00] & 0.00000 & 0.00000 & 0.00000 \\
\midrule
TabICL-v2 & 14d death & 0.2527 & $-$0.00002 & [$-$0.41, +0.09] & $-$0.00002 & +0.00003 & +0.00003 \\
 & 6m death & 0.4267 & +0.00001 & [$-$0.17, +0.36] & +0.00001 & $-$0.00002 & $-$0.00003 \\
 & 6m death/dep. & 0.5228 & 0.00000 & [+0.00, +0.00] & 0.00000 & 0.00000 & 0.00000 \\
\bottomrule
\end{tabular}

%% file: tables/tabS4_ist1_dir.tex
\begin{tabular}{llcccc}
\toprule
Model & Outcome & Age $+10$y & Alert$\to$Drowsy & Drowsy$\to$Uncon. & Arm deficit \\
\midrule
Unconstrained-LR & 14d death & 0.00\% & 0.00\% & 0.00\% & 0.00\% \\
 & 6m death & 0.00\% & 0.00\% & 0.00\% & 0.00\% \\
 & 6m death/dep. & 0.00\% & 0.00\% & 0.00\% & 0.00\% \\
\midrule
Sign-LR & 14d death & 0.00\% & 0.00\% & 0.00\% & 0.00\% \\
 & 6m death & 0.00\% & 0.00\% & 0.00\% & 0.00\% \\
 & 6m death/dep. & 0.00\% & 0.00\% & 0.00\% & 0.00\% \\
\midrule
Spline-LR & 14d death & 0.00\% & 0.00\% & 0.00\% & 0.00\% \\
 & 6m death & 0.00\% & 0.00\% & 0.00\% & 0.00\% \\
 & 6m death/dep. & 0.08\% & 0.00\% & 0.00\% & 0.00\% \\
\midrule
HistGBDT & 14d death & 5.29\% & 0.28\% & 1.11\% & 0.61\% \\
 & 6m death & 1.76\% & 0.28\% & $<$0.31\% & 0.00\% \\
 & 6m death/dep. & 1.03\% & 0.80\% & 0.00\% & 2.92\% \\
\midrule
Mono-HistGBDT & 14d death & 0.00\% & 0.00\% & 0.00\% & 0.00\% \\
 & 6m death & 0.00\% & 0.00\% & 0.00\% & 0.00\% \\
 & 6m death/dep. & 0.00\% & 0.00\% & 0.00\% & 0.00\% \\
\midrule
TabPFN-3.5 & 14d death & 0.00\% & 0.00\% & 0.00\% & 0.00\% \\
 & 6m death & 0.00\% & 0.00\% & 0.00\% & 0.85\% \\
 & 6m death/dep. & 0.00\% & 0.00\% & 0.00\% & $<$0.61\% \\
\midrule
TabICL-v2 & 14d death & 0.00\% & 0.00\% & 0.00\% & 0.00\% \\
 & 6m death & 0.00\% & 0.00\% & 0.00\% & 0.73\% \\
 & 6m death/dep. & 0.00\% & 0.00\% & 0.00\% & 1.58\% \\
\midrule
MonotoneTabPFN (K=1 age) & 6m death & 0.00\% & -- & -- & -- \\
\bottomrule
\end{tabular}